%% file: main.tex
\documentclass[11pt,letterpaper]{article}
\usepackage[letterpaper,margin=1in]{geometry}
\usepackage{titling}
\usepackage[T1]{fontenc}
\usepackage{amsmath}
\usepackage{graphicx}
\usepackage{booktabs}
\usepackage{array}
\usepackage{longtable}
\usepackage[justification=justified]{caption}
\usepackage[section]{placeins}
\usepackage{authblk}
\usepackage[round,authoryear]{natbib}
\usepackage[colorlinks=true, allcolors=blue]{hyperref}
\usepackage{subcaption}
\renewcommand{\thefootnote}{\fnsymbol{footnote}}
\begin{document}

\title{Evaluating Machine Approaches for Electrical Transmission Tower Detection from Optical Imagery}
\author[1,$\dagger$]{Justin Guthrie}
\author[1,$\dagger$]{Dante Groccia}
\author[1,*]{Edward Oughton}

\affil[1]{Department of Geography and Geoinformation Science, George Mason University,
Fairfax, Virginia, United States}

\date{}
\predate{}\postdate{}
\maketitle

\renewcommand{\thefootnote}{\fnsymbol{footnote}}
\footnotetext[1]{Corresponding author: Edward Oughton, Department of Geography and
Geoinformation Science, George Mason University, Fairfax, VA, 22030, United States.
\texttt{eoughton@gmu.edu}}
\footnotetext[2]{These authors contributed equally to this work.}
\renewcommand{\thefootnote}{\arabic{footnote}}
\setcounter{footnote}{0}

\begin{abstract} 
Critical infrastructure faces constant risk from natural disasters. Vulnerability modeling requires detailed and current knowledge of asset locations and their surrounding land cover, yet reliable inventories remain incomplete for many countries. Automated detection of electrical transmission towers offers promise, but existing methods do not generalize to the resolution and viewing geometry of nationally available optical sources. This study evaluates seven deep learning models (YOLOv8m, YOLOv9m, YOLOv10m, YOLOv11m, RetinaNet, Faster R-CNN, DETR), comparing performance against existing OpenStreetMap inventories. We also contribute an annotated dataset of 1,742 transmission tower instances across 5,044 images, drawn from ten balancing authorities across the United States. YOLOv8m scored highest on detecting tower centroids, at 85.5 percent, and had a 64.6 percent intersection-over-union score. For nine tested areas, we found every model displayed 12 to 48 percent superior performance on the higher voltage lines (345 kV and above) compared to lower voltage lines.
\end{abstract}
\newpage

\section{Introduction}\label{sec:intro}
Critical infrastructure, such as power networks, faces many hazards, including windstorms, wildfires, flooding, lightning, ice storms, earthquakes, and geomagnetic disturbances, with each potentially damaging these assets through distinct failure modes \citep{karagiannakis2025, dikshit2023wind, nazemi2024wildfire, hou2023ice, oughton2026spaceweather, wilkerson2026gic}. Yet, hundreds of thousands of kilometers of transmission lines (>69 kV) and lattice towers carry electricity across the world which need protecting. Under a 1-in-100-year hazard, expected damage to the United States (U.S.) transmission network (161 kV and above) reaches up to 137 million USD for tropical cyclone wind and 46 million for riverine flooding \citep{bor2026multihazard}, while total macroeconomic impacts can be much higher for the full duration of an event \citep{sprintson2026AssessingSensitivitiesInput}. \newline

Effective systematic risk assessment for critical infrastructure depends on current and accurate knowledge of asset locations and characteristics \citep{verschuur2024quantifying, nirandjan2024vulnerability, ye2024powergrids, guthrie2026infrabench, bor2026component, mody2026substation}. Traditional approaches to infrastructure mapping rely on utility records and crowdsourced data, which are costly to collect and often temporally inconsistent \citep{huang2022, nirandjan2022spatially, colombo2025african, batista2019harci, larsson2023data, oughton2026telecom}. Satellite imagery now offers a scalable alternative for localization, providing coverage of nearly all of the globe at varying resolutions and costs, some of which are sufficient to locate large transmission towers \citep{tuia2025ai}. However, existing deep learning benchmarks for transmission tower detection have been developed almost exclusively using close range drone footage (which is expensive to scale), where towers occupy hundreds of pixels and exhibit fine structural detail \citep{karadeniz2026, liu2026review}. When overhead sensors have been used, the task has mostly been approached from synthetic aperture radar (SAR) imagery \citep{gao2019ssd, zeng2017}. The closest optical precedent compares two different model architectures on tower imagery \citep{wang2019tower}, though at inspection scale, not survey scale. In another example, power towers and poles have been detected over Vietnam using Faster R-CNN with a ResNet-101 backbone \citep{ye2025}, working from pan-sharpened WorldView-3 at 30--40 cm acquired on request. \newline

Given this context, we identify three research questions to be investigated in this paper: 
\begin{enumerate}
    \item How does performance vary across detection models using overhead optical imagery?
    \item To what extent does transmission tower detection vary by voltage class and land cover category?
    \item How closely do machine approaches for tower detection agree with existing crowdsourced tower inventories?
\end{enumerate}

\begin{figure}[t]
  \centering
  \fbox{\includegraphics[width=\textwidth]{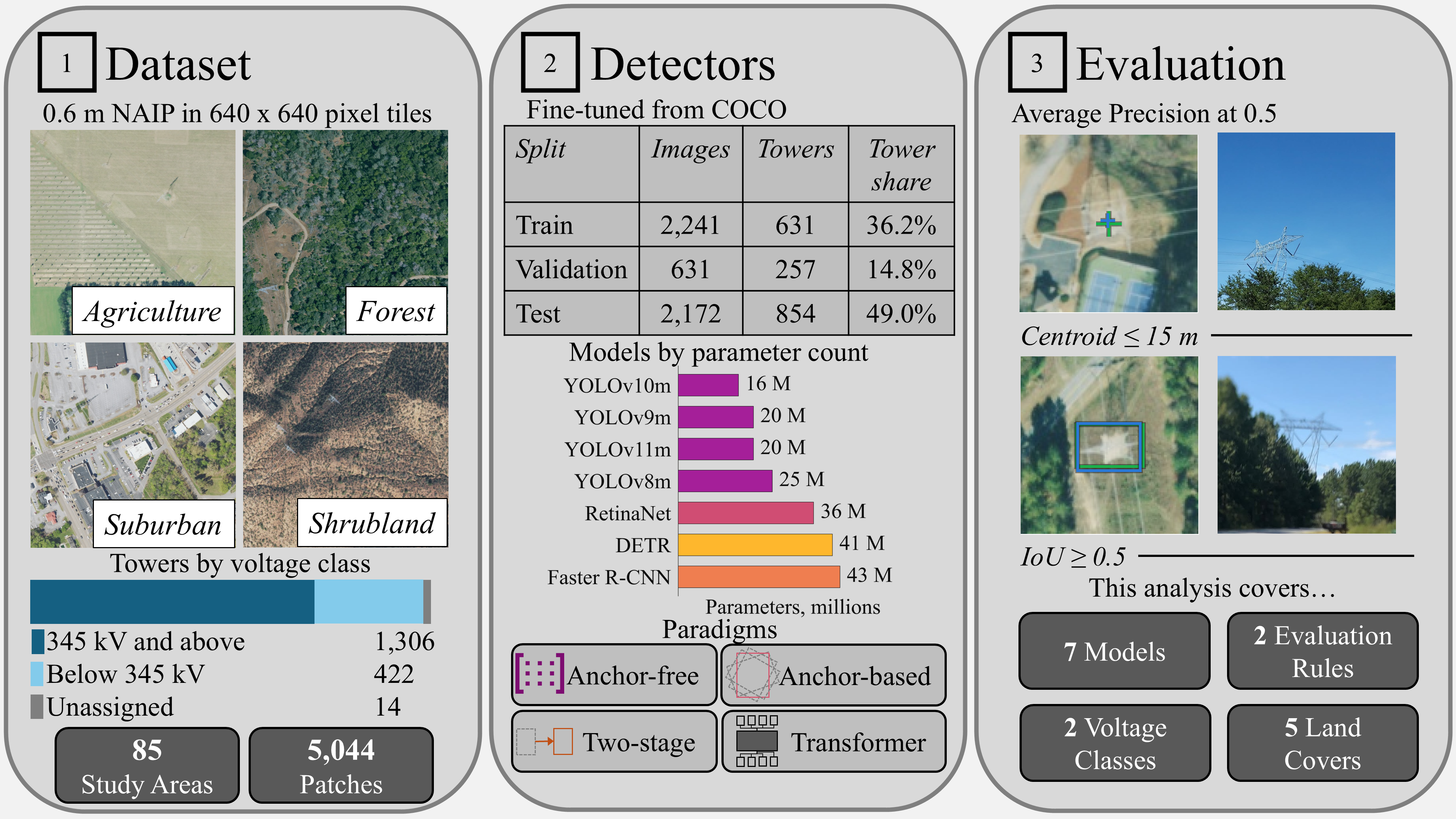}}
  \caption{Optical imagery at 0.6 m resolution is collected for each of the 85 study areas. The imagery is tiled into 640 $\times$ 640 patches, 5,044 of which are annotated. Then, seven detection models spanning four detection paradigms are fine-tuned on those images.}
  \label{fig:hero}
\end{figure}

Consequently, this study makes two primary contributions (see Figure~\ref{fig:hero}). The first is a systematic assessment of seven deep learning object detection models spanning four structurally distinct detection paradigms. These include single-stage anchor-free detectors (YOLOv8m, YOLOv9m, YOLOv10m, YOLOv11m), a single-stage anchor-based detector (RetinaNet), a transformer-based detector (DETR), and a two-stage region proposal detector (Faster R-CNN). Quantitative results are reported across detection models, voltage classes, and land cover categories, to characterize how detection performance varies with structural and environmental context. The second is an annotated dataset of 1,742 transmission tower instances spanning ten balancing authorities across the U.S.

\section{Methods}\label{sec:methods}
\begin{figure}[htbp]
  \centering
  \fbox{\includegraphics[width=\linewidth]{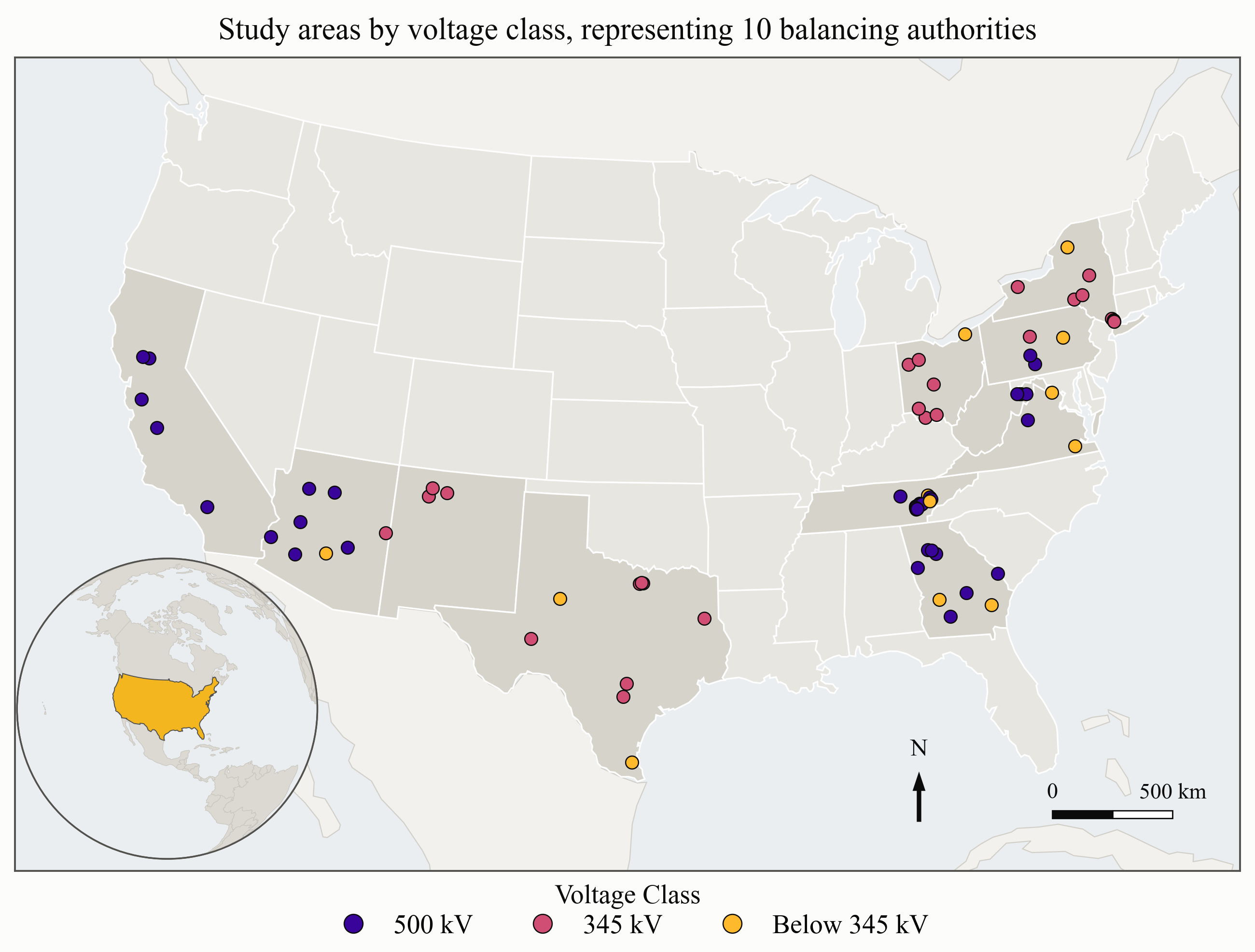}}
  \caption{Study areas by voltage class. Color gives the most common voltage class of the study area's annotated towers. The 85 areas span 10 balancing authorities: the Pennsylvania-New Jersey-Maryland Interconnection (PJM) at 19 areas, Tennessee Valley Authority (TVA) at 16, New York Independent System Operator (NYISO) at 11, Electric Reliability Council of Texas (ERCOT) at 11, Southern Company Services (SoCo) at 9, Arizona Public Service (APS) at 8, California Independent System Operator (CAISO) at 5, Western Area Power Administration in the Desert Southwest (WAPA-DSW) at 3, Public Service Company of New Mexico (PNM) at 2, and the Salt River Project (SRP) at 1 area. A study area has a median extent of 7.4 by 5.7 km, which is about 0.3 mm at this scale. Therefore, the study areas are denoted by points. Seven study areas have no annotated tower, so they are not drawn here.}
  \label{fig:operators}
\end{figure}

This study uses optical imagery (red, green, blue, and near infrared bands) at 0.6 m ground sample distance, acquired on a recurring multi year cycle. Of the four bands provided, we use the RGB bands. Across ten balancing authorities, 85 study areas (see Figure~\ref{fig:operators}) are selected to span a range of transmission voltage classes and regional land cover conditions with 78 of them having towers. No study area in one split lies within 9.5 km of a study area in another, so the train, validation, and test sets are spatially distinct.

%%%%%%%%%%%%%%%%%%%%%%%%%%%%%%%%%
% figure 1
%%%%%%%%%%%%%%%%%%%%%%%%%%%%%%%%%

%%%%%%%%%%%%%%%%%%%%%%%%%%%%%%%%%
% figure 2
%%%%%%%%%%%%%%%%%%%%%%%%%%%%%%%%%

\subsection{Selected models}\label{sec:selected_models}
Seven object detection models are evaluated, spanning four structurally distinct detection paradigms. The single-stage anchor-free paradigm is represented by four models from the Ultralytics YOLO family \citep{gallagher2025surveying}, including YOLOv8m (25 M parameters) \citep{jocher2023yolov8}, YOLOv9m (20 M) \citep{wang2024yolov9}, YOLOv10m (16 M) \citep{wang2024yolov10}, and YOLOv11m (20 M) \citep{jocher2024yolo11}. These models predict class and bounding box directly on a dense grid of feature map locations without an intermediate region proposal stage. The transformer paradigm is represented by DETR \citep{carion2020detr} with a ResNet-50 backbone (41 M) \citep{he2016resnet}, implemented via HuggingFace Transformers and using standard multi-head self-attention. The two-stage paradigm is represented by Faster R-CNN \citep{ren2015faster} with a ResNet-50 Feature Pyramid Network backbone (43 M) \citep{he2016resnet, lin2017fpn}, which generates candidate regions through a region proposal network before classifying each one independently. RetinaNet with the same backbone (36 M) \citep{lin2017focal} represents the single-stage anchor-based paradigm, classifying a dense set of predefined anchor boxes under a focal loss.
\newline

All seven are initialized from official pretrained Common Objects in Context (COCO) weights \citep{lin2014coco} and fine-tuned on the annotated training set described in Section~\ref{sec:dataset_stats}. Initializing from a detector pretrained on natural imagery instead of from random weights follows standard practice for small target domain datasets, where pretrained low and mid level feature representations substantially improve convergence and final performance \citep{yosinski2014}. Overhead imagery differs from natural imagery in ways that complicate this transfer, including its spectral bands and its scale \citep{rolf2024mission}. An alternative domain also exists, as TTPLA \citep{abdelfattah2020ttpla} annotates transmission towers and power lines in unmanned aerial vehicle (UAV) imagery at 3,840 by 2,160 pixels, where a tower occupies far more pixels than it does in 0.6 m imagery. COCO initialization and a common input size are used throughout, since preprocessing choices alone can reorder architectures on remote sensing benchmarks \citep{corley2024revisiting}. The full training configurations are given in Section~\ref{si:training}.

\subsection{Study area selection}\label{sec:study-area}
Transmission study area locations are identified using the public U.S. Electric Power Transmission Lines feature layer from the U.S. Homeland Infrastructure Foundation-Level Data (HIFLD) program \citep{esri2024}. HIFLD attributes voltage to transmission lines rather than to individual towers, and no comparable U.S. public inventory of tower locations exists. The median separation between an annotated structure and the nearest line of any voltage is 3 m, and 50 of 1,742 structures (3 percent) lie more than 100 m from any HIFLD line. Proximity is still only an approximate indicator of the voltage a tower holds, because lines of differing classes often share a right-of-way, so the nearest line is not always the one a structure carries. An example occurs in the Tennessee study areas, where a clear lattice structure carries a 161 kV line that the 345 kV filter excludes. The structure is present in the imagery irrespective of the attribute used to select the study area and is annotated accordingly. \newline

The selection of study areas focuses on transmission lines at 345 kV and above, primarily because lattice towers have larger pixel footprints than smaller wooden poles on distribution lines. The poles are excluded on the basis that their smaller footprints would be undetectable at the imagery's 0.6 m Ground Sample Distance (GSD), consistent with one study which reports that poles exhibit very few visible features even in pan-sharpened WorldView-3 imagery at 30--40 cm \citep{ye2025}. Towers below 345 kV frequently share study areas with the annotated towers: across the 85 study areas, 30 (35 percent) contain at least one kilometer of line below 345 kV within the imagery extent, and circuits below 345 kV account for 260 of the 757 kilometers of transmission line falling inside the annotated imagery. Therefore, these lower voltage towers are annotated wherever they visually match the transmission lattice structure or H-frame form of the towers at 345 kV and above, and they account for 422 of 1,742 annotated instances (24.2 percent). Study areas are also chosen to span a range of land covers, so that performance can be measured across differing terrain. For example, in Texas (ERCOT), the study areas span across flat pasture and shrubland terrain. In Tennessee (TVA), the study areas pass through forests and suburban environments in the Cumberland Plateau region. In West Virginia (under PJM jurisdiction), the study areas run directly through mountainous Appalachian terrain with denser canopy cover. \newline

The intention in selecting these study areas is to spread each voltage class across several regions, so that voltage class is not determined by balancing authority, as in single region studies. That intention is only partly realized. Each class does appear in several balancing authorities, but only two out of the ten carry both voltage classes, so voltage class remains almost perfectly collinear with balancing authority.

\subsection{Annotation protocol}\label{sec:annotation}
\begin{figure}[htbp]
  \centering
  \fbox{\includegraphics[width=\linewidth]{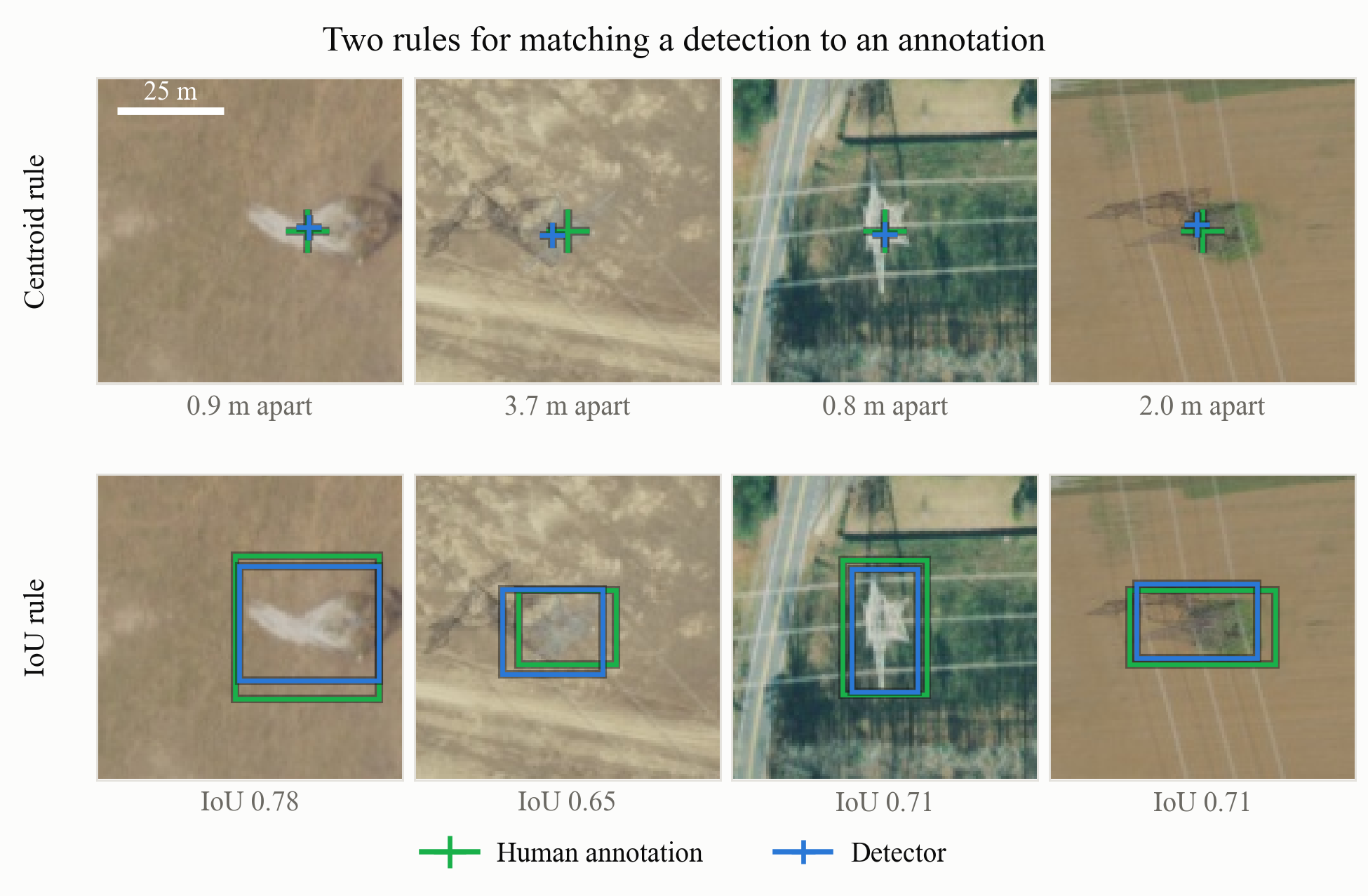}}
  \caption{The centroid and IoU rules drawn on the same four patches. The centroid rule reduces each detection to a point and counts a match when the two points fall within 15 m of each other. The IoU rule compares extent and counts a match when the intersection of the two boxes covers at least half of their union. Green is the human annotation and blue is the YOLOv8m detector.}
  \label{fig:cvat}
\end{figure}

We select optical imagery from the National Agriculture Imagery Program (NAIP) over commercial satellite alternatives because it is free and publicly available, which is what makes coverage at this scale affordable \citep{naip}. We download the NAIP tiles intersecting the selected study areas and clip them to the study area's extent, then slice them into 640 $\times$ 640 pixel patches with 10 percent overlap between adjacent patches. This reduces boundary truncation of objects near patch edges \citep{akyon2022}. Patches are annotated using a single bounding box class ("tower") for lattice and H-frame transmission structures. Tower geometry varies across the dataset, so a tower imaged near nadir reads as a compact footprint, while off nadir it leans away from the sensor and its annotated extent stretches along the direction of the lean (Figure~\ref{fig:cvat}). As the visible footprint and the top of the tower are then not colocated, box extent is a weaker basis for matching than box center, which is what motivates the centroid rule in Section~\ref{sec:iou_centroid}. Conductors and cables are not annotated, as their physical diameter of 24 to 32 millimeters falls below or near the pixel resolution limit of 0.6 m NAIP imagery \citep{matikainen2016, chen2016}. \newline

Table~\ref{tab:split} reports the distribution of images and instances by their training, validation, or testing designation. All annotations are performed by two annotators for 50 base images, while the rest of the dataset is reviewed by one annotator. The second annotator reviews images gathered from Georgia, Ohio, and Texas study areas, of which 43 are returned and scored under the same two rules used for model evaluation. Agreement is high by centroid and low by intersection-over-union (IoU): F1 0.860 under the 15 m centroid rule against 0.395 at IoU 0.5. \newline

Across the 37 pairs matched by center distance, the median box center offset is 4.9 pixels (2.9 m), while the second annotator's boxes are systematically larger, with a median area ratio of 1.62 relative to the reference. The two annotators agree closely on where a tower is and less on how far it extends, and the IoU figure measures only the latter. Because every image handed to the second annotator is a true positive, presence agreement (Cohen's $\kappa$) and a false positive rate are not estimable from this sample. Agreement is assessed for detection and localization only.

%%%%%%%%%%%%%%%%%%%%%%%%%%%%%%%
% figure 3
%%%%%%%%%%%%%%%%%%%%%%%%%%%%%%%

\subsection{Dataset statistics}\label{sec:dataset_stats}
The final dataset contains 1,742 unique tower instances across 5,044 images, drawn from the 78 of 85 study areas that have at least one annotated structure. Of those 5,044 images, 3,963 (78.6 percent) contain no transmission tower. Every ground truth box is inside an image containing a tower, so restricting evaluation to those images leaves the recall unchanged, while removing every opportunity for a false positive. Table~\ref{tab:split} summarizes the dataset's training, validation, and testing distribution. The training split contains 2,241 base training images augmented to a total of 16,177, while the validation and test sets remain unchanged. Splits are defined at the study area level so that no study area contributes imagery to more than one split. Random splits of spatially autocorrelated imagery inflate measured performance, sometimes substantially \citep{karasiak2022spatial, kattenborn2022spatial}, and splitting for each study area is the object detection analog of the spatial cross-validation that past work recommends \citep{sun2023spatialcv}. Every split is spatially independent, and no NAIP tile appears in more than one split. \newline

%%%%%%%%%%%%%%%%%%%%%%%%%%%%%%%
% table 2
\begin{table}[htbp]
  \centering
  \begin{tabular}{@{}lrrrr@{}}
    \toprule
    Split & Total images & Images with towers & Images without towers & Tower instances \\
    \midrule
    Train      & 2,241 &   437 & 1,804 &   631 \\
    Validation &   631 &   162 &   469 &   257 \\
    Test       & 2,172 &   482 & 1,690 &   854 \\
    \midrule
    Total      & 5,044 & 1,081 & 3,963 & 1,742 \\
    \bottomrule
  \end{tabular}
  \caption{Train, validation, and test split of transmission tower images
           and instances.}
  \label{tab:split}
\end{table}
%%%%%%%%%%%%%%%%%%%%%%%%%%%%%%%

Land cover is assigned to each patch from the National Land Cover Database (NLCD) via spatial joins on each image. Table~\ref{tab:landcover-voltage} reports annotated instances by land cover and voltage class. Voltage class is taken from the nearest HIFLD transmission line within 300 m, and towers with no mapped 345 kV or higher line in range are left unassigned.

%%%%%%%%%%%%%%%%%%%%%%%%%%%%%%%
% table 3
\begin{table}[htbp]
  \centering
  \begin{tabular}{@{}lrrrr@{}}
  \toprule
  Land cover & 345\,kV and above & Below\,345\,kV & Unassigned & Total \\
  \midrule
  Agriculture & 432 & 154 & 1 & 587 \\
  Forest      & 488 & 133 & 3 & 624 \\
  Suburban    & 167 & 124 & 6 & 297 \\
  Shrubland   & 209 &   8 & 4 & 221 \\
  Other       &  10 &   3 & 0 &  13 \\
  \midrule
  Total       & 1{,}306 & 422 & 14 & 1{,}742 \\
  \bottomrule
\end{tabular}
  \caption{Annotated tower instances by land cover (assigned to each patch from the NLCD) and voltage class. Counts are instances since one patch may contain towers on more than one line. Voltage class is taken from the nearest HIFLD transmission line within 300\,m, and towers with no mapped 345\,kV\,+ line in range are left unassigned. When lines of differing classes share a right-of-way, this assignment is uncertain. Additionally, 12.4 percent of towers have a runner-up line of a different voltage class.}
  \label{tab:landcover-voltage}
\end{table}
%%%%%%%%%%%%%%%%%%%%%%%%%%%%%%%

\subsection{IoU versus centroid detections}\label{sec:iou_centroid}
Detection performance is reported as average precision at 0.5 (AP@0.5) with a bootstrap across each study area. The bootstrap resamples entire study area segments with replacement, treating each study area as the unit of observation. This approach accounts for spatial autocorrelation among patches within a study area \citep{kattenborn2022spatial}, where individual patches inherit the acquisition conditions of one flight and the terrain and tower density of one study area. AP@0.5 is measured on the full test split. Meanwhile, the bootstrap of 1,000 resamples over the 32 test study area segments supplies the standard error and the 95 percent confidence interval, taken as the 2.5th and 97.5th percentiles of the resampled estimates. Error bars in all figures are plus or minus one standard error. \newline

Detections are matched to ground truth under two rules in this study. The first is the conventional IoU threshold at 0.5. The second matches each detection to the nearest unclaimed ground truth box whose center is within 15m. Under both rules, each ground truth box may be claimed at most once, and every unmatched detection is counted as a false positive. A model therefore cannot improve its score by emitting larger or more boxes. \newline

Reporting both the IoU and centroid rules is motivated by a property of box matching at this object scale. For two boxes differing in linear size by a factor $r$, $IoU = 1/r^2$, so any $r \geq 1.42$ fails a 0.5 threshold regardless of how precisely the object is located. With a median ground truth box size of roughly 30 pixels, this corresponds to a 12 pixel discrepancy in extent. Transmission towers have no consistent extent in overhead imagery (annotators must choose whether to bound the visible footprint, the conductor attachment points, and/or the shadow), so a modest difference in box convention often fails the IoU criterion, even on correctly located detections. \newline

Table~\ref{tab:si-centroid-vs-iou}, in the Supporting Information, reports what this costs for a human annotator and for the strongest detector. Voltage comparisons are computed within study areas and averaged across them, with each model thresholded to 80 percent precision on the test set, or 65 percent under the IoU rule, so that detection rates are comparable across detectors.

\section{Results}\label{sec:results}
\begin{figure}[htbp]
  \centering
  \fbox{\includegraphics[width=\linewidth]{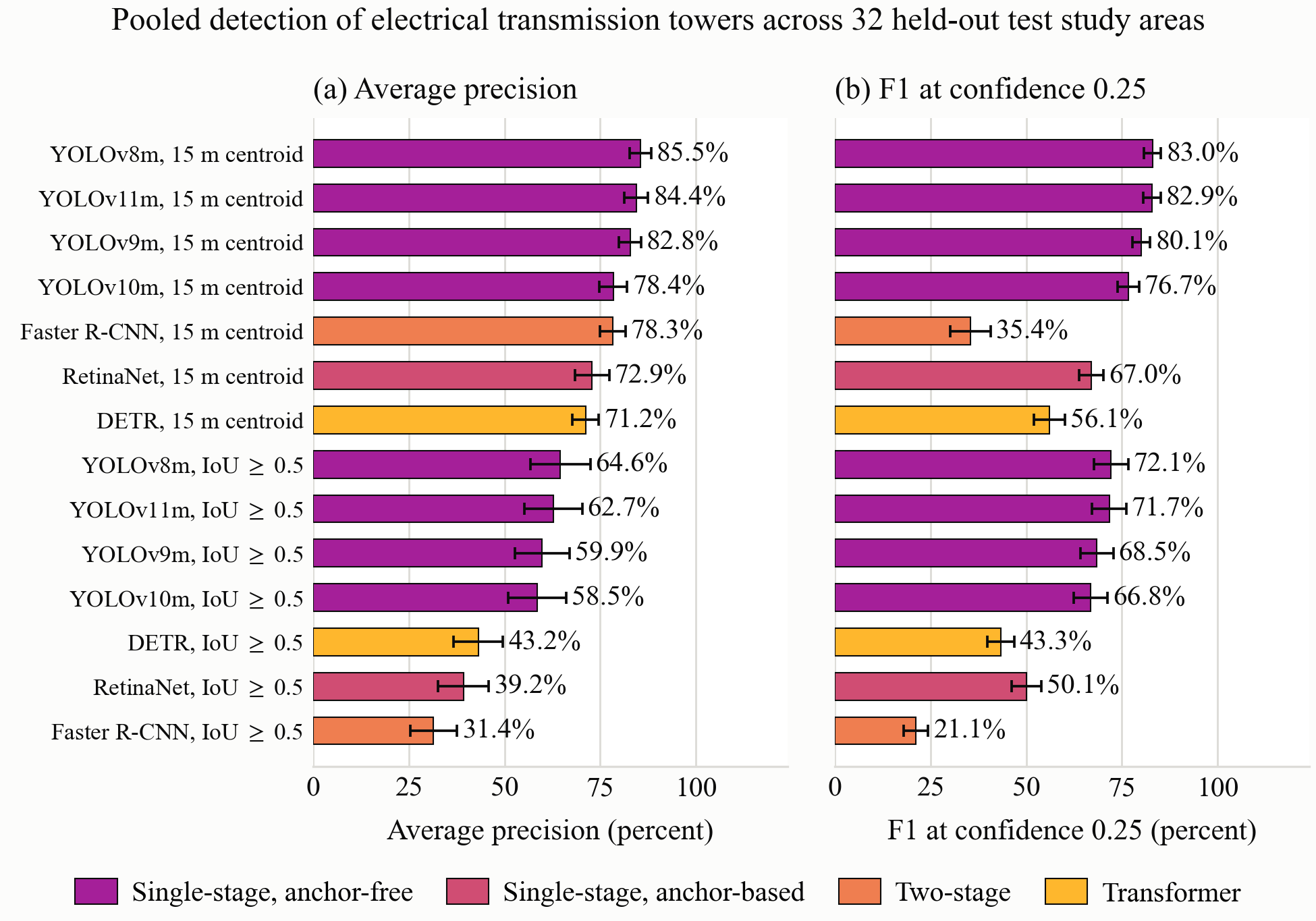}}
  \caption{(a) Pooled average precision (AP) and (b) pooled F1 at confidence 0.25 for each model. Models are colored by detection paradigm and error bars are shown (plus or minus one standard error). Exact percentage values are shown on the right side of each subgraph.}
  \label{fig:performance}
\end{figure}

\begin{figure}[htbp]
  \centering
  \fbox{\includegraphics[width=\linewidth]{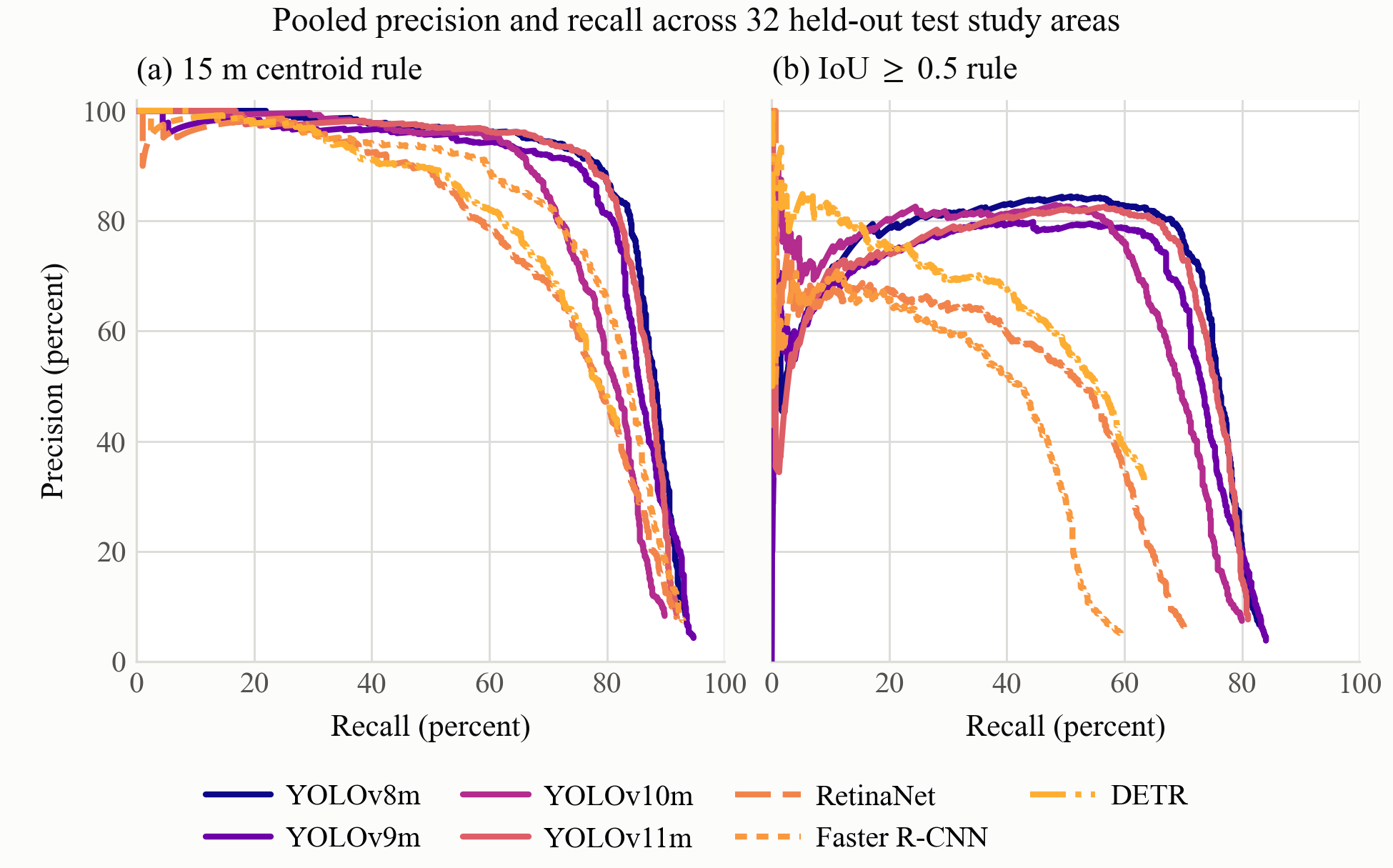}}
  \caption{Precision-recall curves by model. Panel (a) is the precision-recall curve of the 15 m centroid rule, while panel (b) is the IoU rule. Solid lines indicate the single-stage anchor-free YOLO models, long dashes the single-stage anchor-based RetinaNet, short dashes the two-stage Faster R-CNN, and alternating dashes the transformer-based DETR.}
  \label{fig:pr}
\end{figure}

YOLOv8m achieved the highest average precision under both centroid (85.5 percent) and IoU criteria (64.6 percent), and ranked first on F1 as well (Figure~\ref{fig:performance}). The four YOLO variants were not separable from one another at this sample size. Table~\ref{tab:si-architecture} gives the measured values with standard errors and 95 percent confidence intervals. Figure~\ref{fig:pr} shows precision-recall curves for all seven models under both centroid and IoU rules. DETR's curve leaves roughly 18 percent of ground truth instances unrecovered at any confidence threshold. DETR is trained for 300 epochs in the original experiments and for 500 when compared against Faster R-CNN, and its authors describe the model as requiring an much longer training schedule \citep{carion2020detr}. The budget of 75 epochs we used here is well short of that, and underfitted object queries would produce this pattern.

%%%%%%%%%%%%%%%%%%%%%%%%%%%%%%%
% figure 4
%%%%%%%%%%%%%%%%%%%%%%%%%%%%%%%

%%%%%%%%%%%%%%%%%%%%%%%%%%%%%%%
% figure 5
%%%%%%%%%%%%%%%%%%%%%%%%%%%%%%%

\subsection{Detection by voltage class}\label{sec:tower_voltage}

\begin{figure}[htbp]
  \centering
  \fbox{\includegraphics[width=\linewidth]{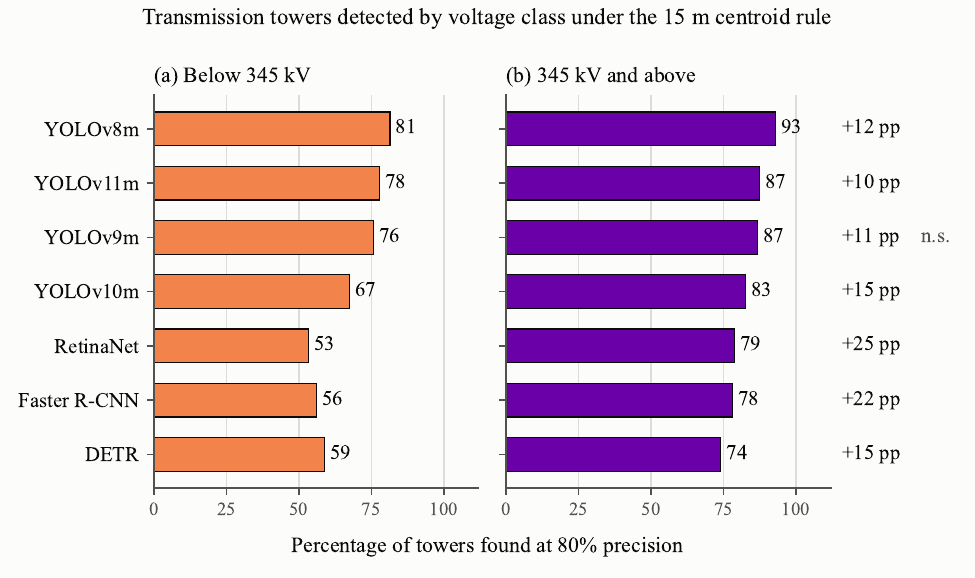}}
  \caption{Towers found by voltage class, within the nine test study areas carrying both classes. Panel (a) is towers on lines below 345 kV and panel (b) is towers on lines at 345 kV and above, with bars starting at zero on a shared scale. Each model has an 80 percent precision threshold on the test set, so detection rates are comparable across detectors. Rates are averaged over study areas with equal weight, which holds state, terrain, utility, and acquisition date constant. The paired difference in percentage points is given at the right of each row, and "n.s." marks a 95 percent confidence interval that includes zero, from 10,000 bootstrap resamples of the nine study areas.}
  \label{fig:voltage}
\end{figure}

In the nine test study areas that carry both voltage classes, every detector found towers on lines of 345 kV and above more often than towers on lower voltage lines in the same study area, by 12 to 48 percent (Figure~\ref{fig:voltage}). Towers on lower voltage lines are also physically smaller (median apparent size 13.5 m against 19.3 m based on the annotator bounding box size), which may contribute. The Supporting Information shows the same comparison under the IoU rule (Figure~\ref{fig:voltage-iou}).

%%%%%%%%%%%%%%%%%%%%%%%%%%%%%%%
% figure 6
%%%%%%%%%%%%%%%%%%%%%%%%%%%%%%%

\subsection{Land cover analysis}\label{sec:landcover}
\begin{figure}[htbp]
  \centering
  \fbox{\includegraphics[width=\linewidth]{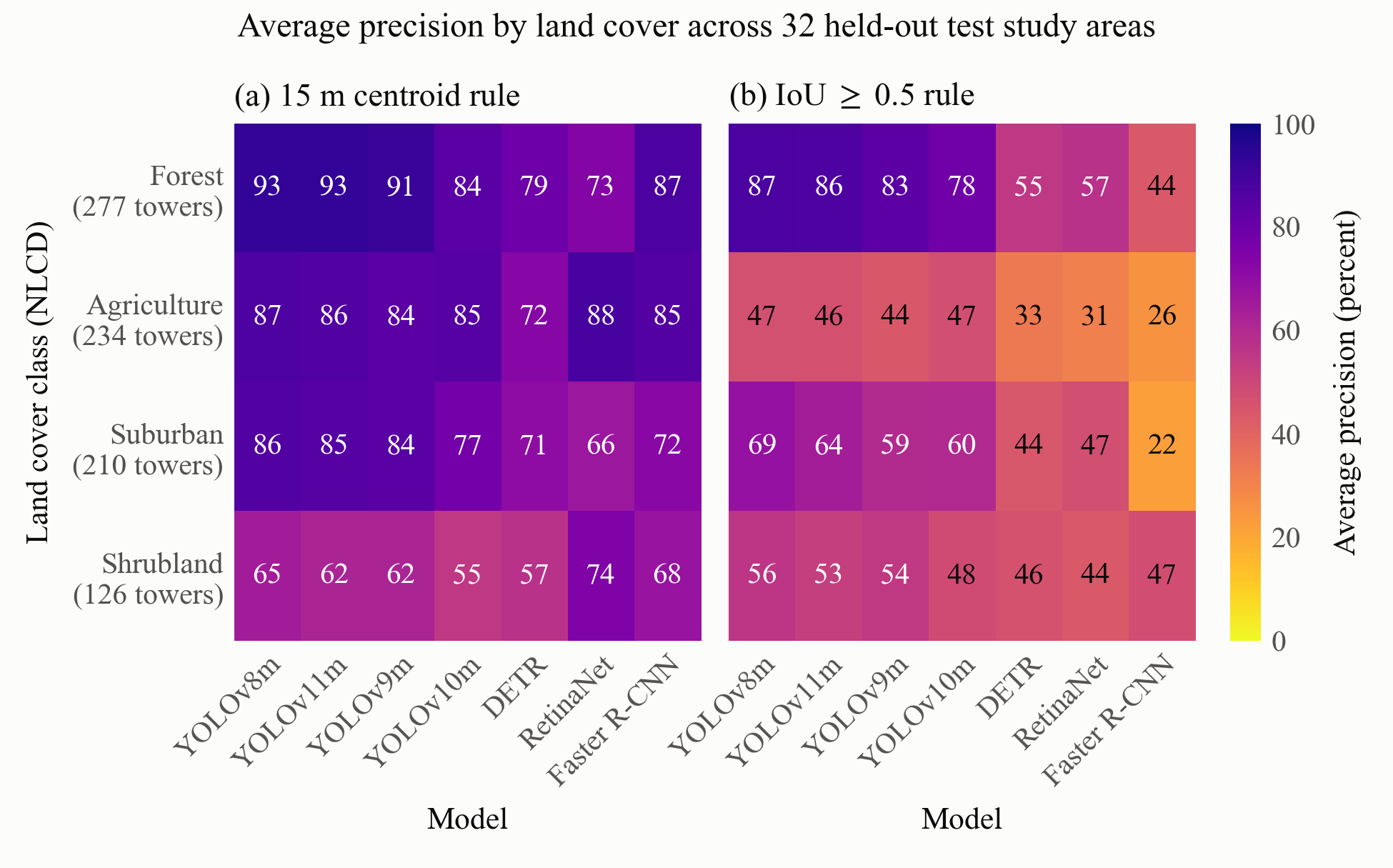}}
  \caption{Detection performance by land cover, for all seven models under (a) the 15 m centroid rule and (b) the IoU $\geq$ 0.5 rule. Cells are average precision as a percentage, under each panel's rule. Land cover is assigned from the NLCD, and row labels give the number of annotated towers in each category. Standard errors per cell are omitted for legibility and are given in Table~\ref{tab:si-landcover}.}
  \label{fig:landcover}
\end{figure}

Figure~\ref{fig:landcover} reports average precision for every model across the test split under both rules, with the land cover for each patch assigned from NLCD. Standard errors per cell are given in Table~\ref{tab:si-landcover}. \newline

%%%%%%%%%%%%%%%%%%%%%%%%%%%%%%%
% figure 7
%%%%%%%%%%%%%%%%%%%%%%%%%%%%%%%

For YOLOv8m, shrubland is the weakest category at 64.7 percent centroid AP against 93.3 percent in forest environments. This ordering is consistent across six of seven (excludes RetinaNet) models. Shrubland study areas fall in the desert Southwest, where transmission lines have no cut right-of-way. \newline

In forested terrain, the cleared corridor hints where a transmission tower is, while in desert environments the tower blends into the background and is often identifiable only by its shadow. However, shrubland study areas contain the largest structures in the dataset (median bounding box size 21.3 m), so the reduced performance there is likely not driven by the apparent size of the towers. \newline

\subsection{Agreement with OpenStreetMap in Virginia}\label{sec:virginia}
In Virginia, there are approximately 10,908 OpenStreetMap (OSM) "power=tower" nodes at 345 kV and above \citep{osm2026}. Running YOLOv8m over the held out Virginia study area yields 21 detections at a confidence threshold of 0.25, of which 19 (90.5 percent) fall within 12 m of an OSM node, at a median separation of 2.9 m. That separation equals the median offset between the two human annotators (Section~\ref{sec:annotation}), so the detector and the inventory agree as closely as two annotators agree with each other. Of the 42 annotated Virginia towers, 38 of them have an OSM node within 12 m, and all 42 have one within 20 m. \newline

However, these figures measure agreement, not completeness. Study areas, not individual structures, were drawn from HIFLD's mapped line geometry, so imagery was sampled where vector data already indicated towers. Annotated towers still sit a median of 3 m from the nearest HIFLD line (Section~\ref{sec:study-area}), and few fall far from mapped geometry, so the sample cannot speak to what the inventory is missing. The two unmatched detections are unverified and are not evidence of gaps in OSM. \newline

Street imagery offers one route to verifying these detections at scale \citep{oughton2026streetsight}. Estimating an unmapped tower rate, however, requires imagery tiled independently of the HIFLD vector data.

\section{Discussion}\label{sec:discussion}
Four findings emerge from these results. First, the models separate far more in localization than in detection. YOLOv8m scores 85.5 percent AP under the centroid rule and 64.6 percent under the IoU rule, a 20.9 point spread within one model, against 14.3 points between the best and worst model under the centroid rule. \newline

Geometry accounts for some of that spread. For two concentric boxes differing in linear size by a factor $r$, $IoU = 1/r^2$, so a box 1.42 times too large fails a 0.5 threshold however precisely the tower is located. The two human annotators disagree on box area by a median factor of 1.62, which is a linear factor of 1.27, and the IoU rule penalizes them on the same grounds it penalizes the detectors. A single IoU figure therefore scores extent as though it were detection. \newline

Second, model performances are separated by the inclusion of background imagery. Scored on the subset of the test split holding towers, recall is unchanged by construction but precision is not. The YOLO variants lose between 0.020 and 0.052 F1 to background imagery, while RetinaNet loses 0.123, DETR loses 0.183, and Faster R-CNN loses 0.275. The ranking barely moves, but the spread between the strongest and weakest model halves when background images are withheld, from 0.476 F1 to 0.241. A benchmark assembled only from positive imagery overstates how close the weaker models are to the strongest, which is why this dataset retains the 78.6 percent of its images that do not have towers. \newline 

Third, what is being detected moves performance more reliably than which detector is used. Within the nine test study areas carrying both voltage classes, where state, terrain, utility, and acquisition date are held constant, towers on lines of 345 kV and above are found more often than towers on lower voltage circuits in the same frame. Land cover divides the results again. Agriculture loses 40.1 percent AP moving from the centroid rule to IoU against 6.0 percent in forest, while shrubland lags every other class. \newline

Fourth, agreement with an existing inventory is not evidence of its completeness. Over a held out Virginia study area, detections fall as close to mapped OpenStreetMap tower nodes as the two human annotators fall to each other. That study area was sampled from HIFLD line geometry, so the annotations and the comparison are both conditioned on the structure having been mapped already. \newline

Two main caveats pertain to how the dataset was built. 
First, the YOLO models receive online augmentation at every epoch while the other three see only the offline set. A comparison of YOLOv11 against a detection transformer found the convolutional detector gained from added training variety where the transformer did not \citep{li2026synthetic}, so this asymmetry probably widens the gap between detection paradigms. Second, both this sample and the Vietnam sample it is compared against are drawn from inventories of mapped assets (either HIFLD or OpenStreetMap) \citep{ye2025}, so neither can measure the detection of infrastructure those inventories do not catalog. \newline

Overall, at this object scale the constraints are the evaluation protocol and the target asset, not the model. With 29 test study areas carrying towers, the bootstrap over each study area cannot resolve differences below roughly 25 percentage points, which is why the four YOLO variants cannot be separated from one another.

\section{Conclusion}\label{sec:conclusion}
Transmission tower locations are needed for hazard modeling, and the imagery that already covers the globe has not been tested for the task. This study fine-tuned seven object detectors on 1,742 towers annotated in 0.6 m NAIP imagery across eleven states and ten balancing authorities, scoring every detection under both a centroid rule and an IoU rule. The dataset, annotations, code, and trained weights are released so the comparisons can be repeated on other study areas and at other voltages. \newline

Across models, the target and the scoring rule (IoU versus centroid) impact performance more than the choice of detector does. YOLOv8m led at 85.5 percent AP under the centroid rule and 64.6 percent under IoU, yet the four YOLO variants could not be separated from one another, and that 20.9 point spread inside a single model exceeds the 14.3 points between the best and worst model under the centroid rule. Detection performance also varied by voltage class and land cover. Towers on lines at 345 kV and above were found more often than towers on lines below 345 kV in the same study area, and performance in shrubland was worse than in every other land cover. Choosing among detectors matters less than, for example, whether the dataset includes background imagery. \newline

Detections were a median of 2.9 m from the nearest OpenStreetMap node over the held out Virginia study area. This equals the median offset between the two human annotators. However, study areas were sampled from HIFLD line geometry, so every tower measured here sits where an inventory already cataloged a tower. A detection inside an existing right-of-way that no OpenStreetMap node describes is a candidate addition to the map, and verifying such candidates would give the first direct estimate of what an inventory misses along study areas it already catalogs. Shrubland and arid study areas are both the weakest cases in this dataset and the least represented in it, so a sample stratified on terrain would separate the contributions of vegetation contrast and shadow geometry, which the present design cannot tell apart. Finally, although no study area contributes imagery to more than one split, every state appears in every split, so these figures describe transfer to unseen study areas and not to unseen operators or regions. A protocol that holds out an operator or a region would measure those cases directly.

\section*{Disclosure Statement}
The authors report there are no competing interests to declare.

\section*{Declaration of generative AI usage}
Generative AI tools were used in the preparation of this work, idea generation, data processing, evaluation and figure generation code released with the paper, to check reported quantities against the underlying data, to proof the paper, and to conduct a literature review. No text, citation, figure, or numerical result was accepted without author verification against the source data, and the authors take full responsibility for the content of this article.

\section*{Data availability statement}\label{sec:data_availability}
The annotated dataset, comprising 1,742 tower instances across 5,044 images in both raw and augmented form, is available at \url{https://huggingface.co/datasets/jmguthrie/tx_tower}, together with the prediction tables for each detection underlying Figures 4 through 7 and the Supporting Information. The fine-tuned weights for all seven models are available at \url{https://huggingface.co/jmguthrie/tx_tower_detection_weights}. Source imagery is from the USDA National Agriculture Imagery Program and is in the public domain, and the annotations are released under CC BY 4.0.

\section*{Code availability}\label{sec:code_availability}
All code supporting this study is available at \url{https://github.com/justing0909/naip-tower-detection}, archived at the release tagged for this publication. The repository is a fork of \url{https://github.com/dgroccia/naip-tower-detection}, developed by D. Groccia, which established the original NAIP acquisition, annotation and model training pipeline. The present work extends that codebase with the study area rebalancing and sampling procedures, the retrained model suite, and the evaluation and figure generation scripts reported here. Analyses were run with Python 3.11 and PyTorch 2.x (CUDA 12.1), and the environment specifications are included in the repository.

\section*{Funding}
JG and EO gratefully acknowledge that this material is based upon work supported by the NSF National Center for Atmospheric Research, which is a major facility sponsored by the U.S. National Science Foundation under Cooperative Agreement No. 1852977. The paper was produced via a project funded through supplemental funding from NSF NCAR Faculty Innovator Program under the same Cooperative Agreement. EO also acknowledges research support via the Integrated Hazard Institute under NASA Cooperative Agreement 80NSSC25M0077.

\section*{Author contributions}
DG and JG contributed equally to this work and are joint first authors. DG established the NAIP acquisition and model training pipeline, and produced the initial study area sample and annotations. JG developed the study area rebalancing and sampling procedures, evaluated the model suite reported here, designed the evaluation protocol, and produced the figures and analysis. EO conceived the study, supplied the natural disaster framing, and supervised the work. All authors reviewed and approved the final manuscript.

\section*{Acknowledgments}
The authors thank the United States Department of Agriculture for making National Agriculture Imagery Program imagery freely available, and the OpenStreetMap contributors whose tower inventory supported the comparison in Section~\ref{sec:virginia}. This project was supported by resources provided by the Office of Research Computing at George Mason University (URL: \url{https://orc.gmu.edu}) and funded in part by grants from the National Science Foundation (Award Number 2018631). \newline

The authors also thank Ackshat Tiwari for his help as the second annotator, helping to derive an inter-annotator agreement value.

\pagebreak
\bibliographystyle{apalike}
\bibliography{references}
\pagebreak
\appendix
\input{supporting_info}

\end{document}

%% file: supporting_info.tex
\appendix
\section{Supporting Information}

\subsection{Detection performance in tabular form}

% ---- Table S1: pooled AP by architecture (numbers behind Figure~\ref{fig:performance}) ----
\begin{table}[htbp]
  \centering
  \small
  \begin{tabular}{@{}lrrcrrc@{}}
    \toprule
    & \multicolumn{3}{c}{15\,m centroid} & \multicolumn{3}{c}{IoU $\geq$ 0.5} \\
    \cmidrule(lr){2-4} \cmidrule(lr){5-7}
    Model & AP & SE & 95\% CI & AP & SE & 95\% CI \\
    \midrule
    YOLOv8m       & 85.5 & 2.8 & [79.1, 90.2] & 64.6 & 7.8 & [48.9, 78.1] \\
    YOLOv11m      & 84.4 & 3.1 & [77.4, 89.6] & 62.7 & 7.6 & [46.9, 75.9] \\
    YOLOv9m       & 82.8 & 2.9 & [76.8, 87.8] & 59.9 & 7.2 & [46.5, 72.9] \\
    YOLOv10m      & 78.4 & 3.6 & [70.7, 84.5] & 58.5 & 7.6 & [43.9, 72.8] \\
    Faster R-CNN  & 78.3 & 3.3 & [70.9, 84.5] & 31.4 & 6.1 & [20.3, 43.8] \\
    RetinaNet     & 72.9 & 4.5 & [64.5, 82.1] & 39.2 & 6.6 & [27.3, 53.2] \\
    DETR          & 71.2 & 3.4 & [64.4, 77.7] & 43.2 & 6.4 & [30.8, 56.3] \\
    \bottomrule
  \end{tabular}
  \caption{Pooled AP@0.5 by model, the numeric form of Figure~\ref{fig:performance}. The AP column is measured on the full test split. The bootstrap (1,000 resamples over the 32 test study area segments, 29 of which hold towers, 854 tower instances) supplies the standard error and the 2.5th--97.5th percentile interval. AP is average precision, SE the standard error, and CI the confidence interval.}
  \label{tab:si-architecture}
\end{table}

% ---- Table S2: land cover AP with SEs (numbers behind Figure~\ref{fig:landcover}) ----
\begin{table}[htbp]
  \centering
  \small
  \setlength{\tabcolsep}{4pt}
  \begin{tabular}{@{}lrrrrrrrr@{}}
    \toprule
    & \multicolumn{4}{c}{15\,m centroid} & \multicolumn{4}{c}{IoU $\geq$ 0.5} \\
    \cmidrule(lr){2-5} \cmidrule(lr){6-9}
    Model & Forest & Agric. & Suburb. & Shrub. & Forest & Agric. & Suburb. & Shrub. \\
    \midrule
    YOLOv8m       & 93.3 (1.5) & 86.8 (5.5) & 85.9 (2.2) & 64.7 (11.3) & 87.3 (4.1) & 46.7 (15.9) & 68.6 (9.4) & 55.7 (12.9) \\
    YOLOv11m      & 93.2 (1.8) & 85.9 (6.2) & 84.9 (2.5) & 62.0 (11.9) & 86.5 (4.7) & 46.3 (15.7) & 64.3 (8.5) & 52.6 (13.2) \\
    YOLOv9m       & 91.4 (1.9) & 83.8 (5.5) & 84.3 (2.1) & 61.7 (12.2) & 83.3 (4.0) & 43.8 (14.5) & 59.5 (8.8) & 54.5 (13.4) \\
    YOLOv10m      & 84.3 (3.0) & 85.1 (6.3) & 77.3 (4.3) & 54.9 (13.8) & 78.4 (4.9) & 47.1 (16.0) & 60.0 (7.5) & 48.4 (13.8) \\
    Faster R-CNN  & 87.3 (1.8) & 85.4 (4.8) & 72.0 (5.8) & 67.9 (10.2) & 43.5 (5.8) & 25.6 (10.8) & 22.0 (8.1) & 47.3 (11.4) \\
    RetinaNet     & 73.1 (4.9) & 88.4 (3.3) & 66.5 (4.6) & 74.3 (8.3)  & 57.0 (6.3) & 30.9 (12.4) & 46.9 (7.7) & 43.7 (7.7) \\
    DETR          & 79.2 (2.3) & 72.5 (7.3) & 70.5 (5.7) & 57.1 (10.7) & 55.0 (8.2) & 32.8 (12.4) & 44.2 (6.6) & 45.8 (12.2) \\
    \midrule
    Tower instances & 277 & 234 & 210 & 126 & 277 & 234 & 210 & 126 \\
    \bottomrule
  \end{tabular}
  \caption{AP@0.5 by land cover and model across the test split, the numeric form of Figure~\ref{fig:landcover}, with study area bootstrap standard errors in parentheses. These are the per cell errors omitted from the heatmap for legibility. The instance counts are the test split alone, so they are smaller than the dataset totals in Table~\ref{tab:landcover-voltage}. The agriculture errors under IoU are large because the effect is concentrated in few study areas. AP is average precision.}
  \label{tab:si-landcover}
\end{table}

\clearpage
\subsection{Voltage class, supporting analyses}

% ---- SI figure: voltage by class under the IoU rule ----
\begin{figure}[htbp]
  \centering
  \fbox{\includegraphics[width=\dimexpr\linewidth-2\fboxsep-2\fboxrule\relax]{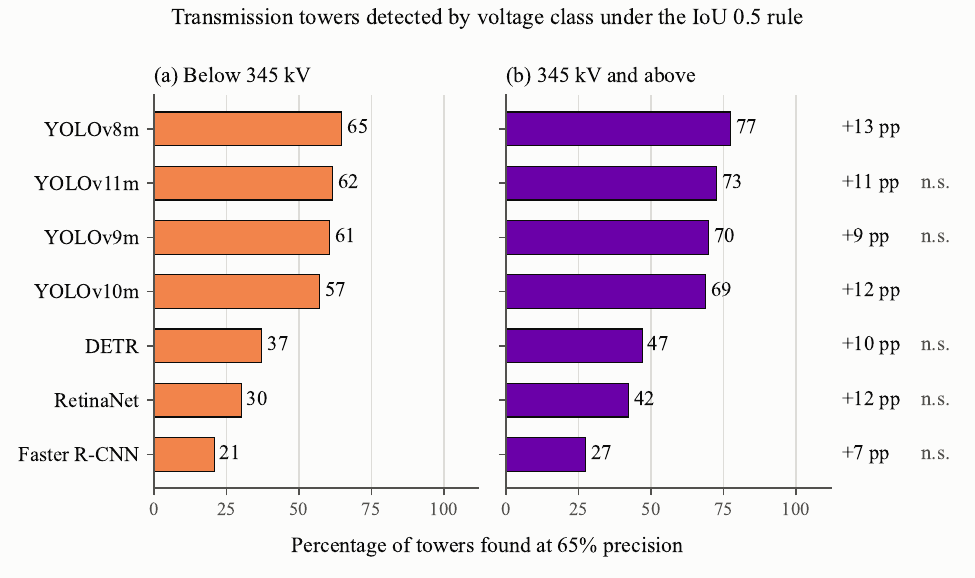}}
  \caption{Towers found by voltage class under the IoU $\geq$ 0.5 rule, the companion to Figure~\ref{fig:voltage}. Panel (a) is towers on lines below 345 kV and panel (b) is towers on lines at 345 kV and above, with bars starting at zero on a shared scale. Each model is thresholded to 65 percent precision here, since not every model reaches 80 percent under this rule. Models are ordered by their panel (b) rate, so the order differs from the main figure.}
  \label{fig:voltage-iou}
\end{figure}

% ---- SI figure: detection rate against apparent tower size ----
% \begin{figure}[htbp]
%   \centering
%   \fbox{\includegraphics[width=\dimexpr\linewidth-2\fboxsep-2\fboxrule\relax]{figures/si_voltage_size_centroid_p80.png}}
%   \caption{Detection rate against apparent tower size with voltage classes
%            plotted separately (a), and the size distribution of the two
%            classes (b). Apparent size is the geometric mean of the annotated
%            box, $\sqrt{wh}$, in meters. The classes converge in the upper two size quartiles
%            and remain apart in the lower two, so size accounts for the
%            difference among larger structures but not among the smallest,
%            where the upper class contributes only 15 towers. Lines are the
%            mean across the seven architectures and the shaded area is their
%            full range. The size axis is binned by quartiles of the pooled
%            distribution, not by fixed distances, so the comparison is
%            unaffected by a uniform change in annotation box size. The smallest size quartile holds 40 percent of below-345 kV towers and 9 percent of those at 345 kV and above.}
%   \label{fig:voltage-size}
% \end{figure}

\clearpage
\subsection{Matching criteria}

% annotation matching
\begin{table}[htbp]
  \centering
  \begin{tabular}{@{}lrrr@{}}
    \toprule
    & Centroid F1 & IoU 0.5 F1 & $\Delta$ \\
    \midrule
    Second human annotator & 0.860 & 0.395 & $-0.465$ \\
    Detector (YOLOv8m)     & 0.830 & 0.721 & $-0.109$ \\
    \bottomrule
  \end{tabular}
  \caption{Agreement under the centroid and IoU rules for a second human annotator and for the strongest detector. The two rows are scored on different samples: the annotator on the 43 images that were labeled twice, and the detector on the full test split, since most of the images labeled twice fell in the training split. The comparison here is intended for change within rows, $\Delta$: moving from centroid to IoU costs a human four times what it costs the detector, because the two annotators agree closely on where a tower is and less on how far it extends.}
  \label{tab:si-centroid-vs-iou}
\end{table}

\clearpage
\subsection{Training configuration}
\label{si:training}

\subsubsection*{Imagery and augmentation}
NAIP was retrieved as imagery with four bands and tiled to RGB, so the near-infrared band is not used by any model reported here. Patches are 640\,$\times$\,640 pixels with 10 percent overlap.

Augmentation was applied offline to the training split only, as the validation and test sets are the unmodified patches. Each patch holding at least one tower was expanded to 36 rotations at 10\textdegree{} steps with reflection padding, and each variant then passed through horizontal and vertical flip ($p=0.5$ each), random resized crop at scale 0.7--1.0 and aspect ratio 0.9--1.1 ($p=0.5$), contrast limited adaptive histogram equalization (CLAHE) at clip limit 2--4 ($p=0.5$), brightness and contrast jitter of $\pm$0.3 ($p=0.8$), hue shift of $\pm$8 with saturation $\pm$30 and value $\pm$10 ($p=0.5$), additive Gaussian noise at $\sigma$ 3.2--7.1 on a 0--255 scale ($p=0.5$), coarse dropout of up to eight holes at most 32 pixels square ($p=0.4$), a synthetic shadow ($p=0.3$), and grid distortion at limit 0.3 ($p=0.3$). Boxes were carried in YOLO format at a minimum visibility of 0.3, and a variant whose boxes all fell below that threshold was discarded. Patches without a tower were kept at one copy each. Transform seeds derive from a hash of the image identifier and the rotation angle, so the set reproduces across machines. This expands the 2,241 base training patches to 16,177.

Hue shift is held to $\pm$8 and random channel permutation is not used, because the cleared right-of-way a tower stands in reads as a color contrast against the surrounding vegetation, which Section~\ref{sec:landcover} identifies as the strongest cue in vegetated terrain.

\subsubsection*{Models}
All seven models were initialized from COCO pretrained weights at seed 42 and trained for 75 epochs. The four YOLO variants were trained with Ultralytics 8.4.223 at batch 16 and 640 pixel input with mixed precision, with early stopping disabled by setting patience equal to the budget. The optimizer was left at automatic selection, which resolved to MuSGD with an initial learning rate of 0.01 decaying to a final factor of 0.01, momentum 0.937, weight decay $5\times10^{-4}$, and a three epoch warm-up at momentum 0.8. The library's online augmentation was left at its defaults: mosaic composition (disabled for the final ten epochs), horizontal flip at $p=0.5$, hue, saturation, and value (HSV) jitter of 0.015, 0.7 and 0.4, translation of 0.1, scaling of 0.5, random erasing at 0.4, and RandAugment. Early stopping was disabled because Ultralytics stops on validation mean average precision (mAP) and the validation split carries 257 boxes, which makes the per epoch figure noisy enough to trigger a premature stop.

Faster R-CNN and RetinaNet were trained from torchvision COCO weights with a two-class head, using AdamW at a learning rate of $1\times10^{-4}$ and weight decay $5\times10^{-4}$ under a cosine schedule, at batch 8 on native 640-pixel patches. DETR was initialized from \texttt{facebook/detr-resnet-50} with the 92 class COCO head replaced, and trained with AdamW at $1\times10^{-4}$ on the transformer and $1\times10^{-5}$ on the backbone, weight decay $1\times10^{-4}$, at batch 4. These three retain the checkpoint with the lowest validation loss. The YOLO models retain the best validation mAP.

Two asymmetries exist for the model comparison in Section~\ref{sec:results}. The YOLO models receive the Ultralytics online augmentation at every epoch while the other three receive only the offline set, and the DETR image processor resizes inputs to a shortest edge of 800 pixels, so DETR trains on upsampled patches where the other six see native 640 pixel input.

\subsubsection*{Hardware}
Training ran on the Hopper cluster at George Mason University, one model per scheduled job: a 40\,GB A100 partition for the YOLO models at roughly 2.8 hours each, and a full 80\,GB A100 for Faster R-CNN, RetinaNet and DETR.

%% file: references.bib
@inproceedings{akyon2022,
  author    = {Aky{\"o}n, Fatih {\c{C}}a{\u{g}}atay and Altinuc, Sinan Onur
               and Temizel, Alptekin},
  title     = {Slicing Aided Hyper Inference and Fine-Tuning for Small Object
               Detection},
  booktitle = {2022 IEEE International Conference on Image Processing (ICIP)},
  year      = {2022},
  pages     = {966--970},
  doi       = {10.1109/ICIP46576.2022.9897990}
}

@article{chen2016,
  author  = {Chen, Yunping and Li, Yang and Zhang, Huixiong and Tong, Ling
             and Cao, Yongxing and Xue, Zhihang},
  title   = {Automatic Power Line Extraction from High Resolution Remote
             Sensing Imagery Based on an Improved {R}adon Transform},
  journal = {Pattern Recognition},
  volume  = {49},
  pages   = {174--186},
  year    = {2016},
  doi     = {10.1016/j.patcog.2015.07.004}
}

@article{huang2022,
  author  = {Huang, Bohao and Yang, Jichen and Streltsov, Artem
             and Bradbury, Kyle and Collins, Leslie M. and Malof, Jordan M.},
  title   = {{GridTracer}: Automatic Mapping of Power Grids Using Deep
             Learning and Overhead Imagery},
  journal = {IEEE Journal of Selected Topics in Applied Earth Observations
             and Remote Sensing},
  volume  = {15},
  pages   = {4956--4970},
  year    = {2022},
  doi     = {10.1109/JSTARS.2021.3124519}
}

@article{matikainen2016,
  author  = {Matikainen, Leena and Lehtom{\"a}ki, Matti and Ahokas, Eero
             and Hyypp{\"a}, Juha and Karjalainen, Mika and Jaakkola, Anttoni
             and Kukko, Antero and Heinonen, Tero},
  title   = {Remote Sensing Methods for Power Line Corridor Surveys},
  journal = {ISPRS Journal of Photogrammetry and Remote Sensing},
  volume  = {119},
  pages   = {10--31},
  year    = {2016},
  doi     = {10.1016/j.isprsjprs.2016.04.011}
}

@inproceedings{yosinski2014,
  author    = {Yosinski, Jason and Clune, Jeff and Bengio, Yoshua
               and Lipson, Hod},
  title     = {How Transferable Are Features in Deep Neural Networks?},
  booktitle = {Advances in Neural Information Processing Systems},
  volume    = {27},
  year      = {2014},
  doi       = {10.48550/arXiv.1411.1792}
}

@article{ye2025,
  author  = {Ye, Mengqi and Ward, Philip J. and De Plaen, Jo{\"e}l J.-F. G.
             and Koks, Elco},
  title   = {A Deep Learning Pipeline to Power Infrastructure Detection in
             High-Resolution Satellite Images},
  journal = {Big Earth Data},
  volume  = {9},
  number  = {3},
  pages   = {525--546},
  year    = {2025},
  doi     = {10.1080/20964471.2025.2490408}
}

@misc{esri2024,
  author       = {{Esri}},
  title        = {{U.S.} Electric Power Transmission Lines (Archive)},
  howpublished = {Feature layer, ArcGIS Living Atlas of the World.
                  Derived from Homeland Infrastructure Foundation-Level Data
                  (HIFLD), U.S. Government},
  year         = {2024},
  note         = {Data currency 30 September 2024; layer archived and no
                  longer maintained},
  url          = {https://www.arcgis.com/home/item.html?id=d4090758322c4d32a4cd002ffaa0aa12},
  urldate      = {2026-12-16}
}

@inproceedings{ren2015faster,
  author    = {Ren, Shaoqing and He, Kaiming and Girshick, Ross and Sun, Jian},
  title     = {Faster {R-CNN}: Towards Real-Time Object Detection with Region
               Proposal Networks},
  booktitle = {Advances in Neural Information Processing Systems},
  volume    = {28},
  year      = {2015},
}

@inproceedings{lin2017focal,
  author    = {Lin, Tsung-Yi and Goyal, Priya and Girshick, Ross and
               He, Kaiming and Doll\'{a}r, Piotr},
  title     = {Focal Loss for Dense Object Detection},
  booktitle = {Proceedings of the IEEE International Conference on Computer
               Vision (ICCV)},
  year      = {2017},
  doi       = {10.1109/ICCV.2017.324},
}

@inproceedings{carion2020detr,
  author    = {Carion, Nicolas and Massa, Francisco and Synnaeve, Gabriel and
               Usunier, Nicolas and Kirillov, Alexander and Zagoruyko, Sergey},
  title     = {End-to-End Object Detection with Transformers},
  booktitle = {Computer Vision -- ECCV 2020},
  series    = {Lecture Notes in Computer Science},
  year      = {2020},
  doi       = {10.1007/978-3-030-58452-8_13},
}

@inproceedings{wang2024yolov9,
  author    = {Wang, Chien-Yao and Yeh, I-Hau and Liao, Hong-Yuan Mark},
  title     = {{YOLOv9}: Learning What You Want to Learn Using Programmable
               Gradient Information},
  booktitle = {Computer Vision -- ECCV 2024},
  series    = {Lecture Notes in Computer Science},
  year      = {2024},
  doi       = {10.1007/978-3-031-72751-1_1},
  note      = {arXiv:2402.13616},
}

@inproceedings{wang2024yolov10,
  author    = {Wang, Ao and Chen, Hui and Liu, Lihao and Chen, Kai and
               Lin, Zijia and Han, Jungong and Ding, Guiguang},
  title     = {{YOLOv10}: Real-Time End-to-End Object Detection},
  booktitle = {Advances in Neural Information Processing Systems},
  volume    = {37},
  year      = {2024},
}

@software{jocher2023yolov8,
  author  = {Jocher, Glenn and Chaurasia, Ayush and Qiu, Jing},
  title   = {Ultralytics {YOLOv8}},
  year    = {2023},
  url     = {https://github.com/ultralytics/ultralytics},
}

@software{jocher2024yolo11,
  author  = {Jocher, Glenn and Qiu, Jing},
  title   = {Ultralytics {YOLO11}},
  year    = {2024},
  url     = {https://github.com/ultralytics/ultralytics},
}

@article{kattenborn2022spatial,
  author  = {Kattenborn, Teja and Schiefer, Felix and Frey, Julian and
             Feilhauer, Hannes and Mahecha, Miguel D. and Dormann, Carsten F.},
  title   = {Spatially Autocorrelated Training and Validation Samples Inflate
             Performance Assessment of Convolutional Neural Networks},
  journal = {ISPRS Open Journal of Photogrammetry and Remote Sensing},
  volume  = {5},
  pages   = {100018},
  year    = {2022},
  doi     = {10.1016/j.ophoto.2022.100018},
}

@article{karasiak2022spatial,
  author  = {Karasiak, Nicolas and Dejoux, Jean-Fran\c{c}ois and
             Monteil, Claude and Sheeren, David},
  title   = {Spatial Dependence Between Training and Test Sets: Another Pitfall
             of Classification Accuracy Assessment in Remote Sensing},
  journal = {Machine Learning},
  volume  = {111},
  pages   = {2715--2740},
  year    = {2022},
  doi     = {10.1007/s10994-021-05972-1},
}

@incollection{sun2023spatialcv,
  author    = {Sun, Kai and Hu, Yingjie and Lakhanpal, Gaurish and
               Zhou, Ryan Zhenqi},
  title     = {Spatial Cross-Validation for {GeoAI}},
  booktitle = {Handbook of Geospatial Artificial Intelligence},
  publisher = {CRC Press},
  year      = {2023},
  doi       = {10.1201/9781003308423-10},
}

@inproceedings{wang2019tower,
  author    = {Wang, Hao and Yang, Guodong and Li, En and Tian, Yunong and
               Zhao, Mengyang and Liang, Zize},
  title     = {High-Voltage Power Transmission Tower Detection Based on
               {Faster R-CNN} and {YOLO-V3}},
  booktitle = {Proceedings of the 38th Chinese Control Conference (CCC)},
  year      = {2019},
  doi       = {10.23919/ChiCC.2019.8866322},
}

@article{gao2019ssd,
  author  = {Gao, Yuan and Yang, Wei and Li, Chunsheng and Zou, Fei},
  title   = {Improved {SSD}-Based Transmission Tower Detection in {SAR} Images},
  journal = {The Journal of Engineering},
  year    = {2019},
  doi     = {10.1049/joe.2019.0568},
}

@article{zeng2017,
  author  = {Zeng, Tao and Gao, Qiang and Ding, Zegang and Tian, Weiming
             and Yang, Yanjiao and Zhang, Ziqing},
  title   = {Power Transmission Tower Detection Based on Polar Coordinate
             Semivariogram in High-Resolution {SAR} Image},
  journal = {IEEE Geoscience and Remote Sensing Letters},
  volume  = {14},
  number  = {12},
  pages   = {2200--2204},
  year    = {2017},
  doi     = {10.1109/LGRS.2017.2748819},
}

@article{karadeniz2026,
  author  = {Karadeniz, Tugce Nur and Ekici, Sami and Avci, Engin},
  title   = {Deep learning-based detection of power transmission lines
             using {YOLOv4} and {YOLOv8}},
  journal = {Scientific Reports},
  volume  = {16},
  pages   = {2382},
  year    = {2026},
  doi     = {10.1038/s41598-025-32200-w},
}

@article{liu2026review,
  author  = {Liu, Jingjing and Liu, Chuanyang},
  title   = {Review of Deep Learning-Based Intelligent Inspection Research for
             Transmission Lines},
  journal = {Computers, Materials \& Continua},
  year    = {2026},
  doi     = {10.32604/cmc.2026.075348},
}

@inproceedings{he2016resnet,
  author    = {He, Kaiming and Zhang, Xiangyu and Ren, Shaoqing and Sun, Jian},
  title     = {Deep Residual Learning for Image Recognition},
  booktitle = {Proceedings of the IEEE Conference on Computer Vision and
               Pattern Recognition (CVPR)},
  year      = {2016},
  doi       = {10.1109/CVPR.2016.90},
}

@inproceedings{lin2017fpn,
  author    = {Lin, Tsung-Yi and Doll\'{a}r, Piotr and Girshick, Ross and
               He, Kaiming and Hariharan, Bharath and Belongie, Serge},
  title     = {Feature Pyramid Networks for Object Detection},
  booktitle = {Proceedings of the IEEE Conference on Computer Vision and
               Pattern Recognition (CVPR)},
  year      = {2017},
  doi       = {10.1109/CVPR.2017.106},
}

@inproceedings{lin2014coco,
  author    = {Lin, Tsung-Yi and Maire, Michael and Belongie, Serge and
               Hays, James and Perona, Pietro and Ramanan, Deva and
               Doll\'{a}r, Piotr and Zitnick, C. Lawrence},
  title     = {Microsoft {COCO}: Common Objects in Context},
  booktitle = {Computer Vision -- ECCV 2014},
  series    = {Lecture Notes in Computer Science},
  year      = {2014},
  doi       = {10.1007/978-3-319-10602-1_48},
}

@misc{osm2026,
  author       = {{OpenStreetMap contributors}},
  title        = {{Planet dump retrieved from \url{https://planet.openstreetmap.org}}},
  howpublished = {\url{https://www.openstreetmap.org}},
  year         = {2026},
  note         = {Virginia \texttt{power=tower} extract retrieved 16 October 2026,
                  via the Overpass API. Data licensed under ODbL 1.0.},
}

@software{oughton2026streetsight,
  author       = {Oughton, Edward J.},
  title        = {edwardoughton/streetsight: streetsight v0.3.0},
  month        = dec,
  year         = 2026,
  publisher    = {Zenodo},
  version      = {v0.3.0},
  doi          = {10.5281/zenodo.25421179},
  url          = {https://doi.org/10.5281/zenodo.25421179},
  swhid        = {swh:1:dir:3746f473694c2aae810dae231601fb2d3b6dd423
                   ;origin=https://doi.org/10.5281/zenodo.25421178;vi
                   sit=swh:1:snp:84acad5eb2922accdd598cf196dc4929aba7
                   beae;anchor=swh:1:rel:f90db5bfcb76001dfa82f6a4a310
                   29fb52e5b6f7;path=edwardoughton-
                   streetsight-99f433e
                  },
}

@article{oughton2026spaceweather,
  author  = {Oughton, Edward J. and Bor, Dennies K. and Weigel, Robert S.
             and Gaunt, C. Trevor and Dogan, Ridvan and Huang, Liling
             and Love, Jeffrey J. and Wiltberger, Michael},
  title   = {Major Space Weather Risks Identified via Coupled
             Physics-Engineering-Economic Modeling},
  journal = {AGU Advances},
  volume  = {7},
  number  = {6},
  pages   = {e2026AV002367},
  year    = {2026},
  doi     = {10.1029/2026AV002367},
}

@article{karagiannakis2025,
  author  = {Karagiannakis, George and Panteli, Mathaios
             and Argyroudis, Sotirios},
  title   = {Fragility Modeling of Power Grid Infrastructure for Addressing
             Climate Change Risks and Adaptation},
  journal = {WIREs Climate Change},
  volume  = {16},
  number  = {1},
  pages   = {e930},
  year    = {2025},
  doi     = {10.1002/wcc.930},
}

@misc{bor2026multihazard,
  author       = {Bor, Dennies and Oughton, Edward J. and Weigel,                     Robert S.
                  and Yang, Ruixin and Clower, Terry and Newman, Andrew
                  and Ramos-Valle, Alexandra N.},
  title        = {A Comparative Multi-Hazard Risk Assessment of the
                  {US} High-Voltage Transmission Network},
  year         = {2026},
  eprint       = {2605.23053},
  archivePrefix = {arXiv},
  primaryClass = {econ.EM},
  doi          = {10.48550/arXiv.2605.23053},
}

@article{sprintson2026AssessingSensitivitiesInput,
  title = {Assessing the {Sensitivities} of {Input}–{Output} {Methods} for {Natural} {Hazard}-{Induced} {Power} {Outage} {Macroeconomic} {Impacts}},
  volume = {46},
  issn = {1539-6924},
  url = {https://onlinelibrary.wiley.com/doi/abs/10.1111/risa.70314},
  doi = {10.1111/risa.70314},
  language = {en},
  number = {9},
  urldate = {2026-09-04},
  journal = {Risk Analysis},
  author = {Sprintson, Matthew and Oughton, Edward J.},
  year = {2026},
  pages = {e70314},
}

@inproceedings{abdelfattah2020ttpla,
  author    = {Abdelfattah, Rabab and Wang, Xiaofeng and Wang, Song},
  title     = {{TTPLA}: An Aerial-Image Dataset for Detection and
               Segmentation of Transmission Towers and Power Lines},
  booktitle = {Proceedings of the Asian Conference on Computer Vision
               ({ACCV})},
  year      = {2020},
  url = {https://openaccess.thecvf.com/content/ACCV2020/papers/Abdelfattah_TTPLA_An_Aerial-Image_Dataset_for_Detection_and_Segmentation_of_Transmission_ACCV_2020_paper.pdf},
}

@article{dikshit2023wind,
  author  = {Dikshit, Saransh and Alipour, Alice},
  title   = {A moment-matching method for fragility analysis of transmission
             towers under straight line winds},
  journal = {Reliability Engineering \& System Safety},
  volume  = {236},
  pages   = {109241},
  year    = {2023},
  doi     = {10.1016/j.ress.2023.109241},
}

@article{nazemi2024wildfire,
  author  = {Nazemi, Mostafa and Dehghanian, Payman
             and Darestani, Yousef and Su, Jinshun},
  title   = {Parameterized Wildfire Fragility Functions for Overhead
             Power Line Conductors},
  journal = {IEEE Transactions on Power Systems},
  volume  = {39},
  number  = {2},
  pages   = {2517--2527},
  year    = {2024},
  doi     = {10.1109/TPWRS.2023.3298769},
}

@article{hou2023ice,
  author  = {Hou, Guangyang and Muraleetharan, Kanthasamy K. and Panchalogaranjan, Vinushika and Moses, Paul and Javid, Amir and Al-Dakheeli, Hussein and Bulut, Rifat and Campos, Richard and Harvey, P. Scott and Miller, Gerald and Boldes, Kirby and Narayanan, Maha},
  title   = {Resilience assessment and enhancement evaluation of power distribution systems subjected to ice storms},
  journal = {Reliability Engineering \& System Safety},
  volume  = {230},
  pages   = {108964},
  year    = {2023},
  doi     = {10.1016/j.ress.2022.108964}
}

@misc{naip,
  author       = {{Earth Resources Observation and Science (EROS) Center}},
  title        = {{USGS EROS} Archive -- Aerial Photography -- National
                  Agriculture Imagery Program ({NAIP})},
  howpublished = {Dataset},
  publisher    = {{U.S. Geological Survey}},
  year         = {2017},
  doi          = {10.5066/F7QN651G}
}

@article{wilkerson2026gic,
  author  = {Wilkerson, L. A. and Weigel, R. S. and Thomas, D. and Bor, D. K. and Oughton, E. J. and Gaunt, C. T. and Balch, C. C. and Wiltberger, M. J. and Pulkkinen, A.},
  title   = {{GIC}-Related Observations During the May 2024 Geomagnetic Storm in the {United States}},
  journal = {Space Weather},
  volume  = {24},
  pages   = {e2025SW004758},
  year    = {2026},
  doi     = {10.1029/2025SW004758}
}

@article{bor2026component,
  author  = {Bor, Dennies K. and Oughton, Edward J. and Peters, Evan A. and Rivera, Noah and Gaunt, C. Trevor and Weigel, Robert S. and Wiltberger, Michael},
  title   = {Systematic Component-Level Characterization of Electricity Transmission Infrastructure for Space Weather Risk Assessment},
  journal = {Space Weather},
  volume  = {24},
  pages   = {e2026SW005166},
  year    = {2026},
  doi     = {10.1029/2026SW005166}
}

@article{mody2026substation,
  author  = {Mody, Haley and Bansal, Namish and Bor, Dennies Kiprono and Groccia, Dante and Oughton, Edward J.},
  title   = {Comparing Object Detection Models for Electrical Substation Component Mapping},
  journal = {Journal of Student-Scientists' Research},
  volume  = {8},
  year    = {2026},
  doi     = {10.13021/jssr2026.5591}
}

@misc{guthrie2026infrabench,
  author       = {Guthrie, Justin and Oughton, Edward J. and Wessels, Konrad and Rice, Matthew and Corley, Isaac A.},
  title        = {{Infra-Bench CLS}: A Global, Open-Source Benchmark for Critical Infrastructure Classification with {Earth} Observation Foundation Models},
  year         = {2026},
  howpublished = {arXiv:2609.09482},
  doi          = {10.48550/arXiv.2609.09482}
}

@article{verschuur2024quantifying,
  author  = {Verschuur, Jasper and Fern{\'a}ndez-P{\'e}rez, Alberto and M{\"u}hlhofer, Evelyn and Nirandjan, Sadhana and Borgomeo, Edoardo and Becher, Olivia R. E. and Voskaki, Asimina and Oughton, Edward J. and Stankovski, Andrej and Greco, Salvatore F. and Koks, Elco E. and Pant, Raghav and Hall, Jim W.},
  title   = {Quantifying climate risks to infrastructure systems: A comparative review of developments across infrastructure sectors},
  journal = {PLOS Climate},
  volume  = {3},
  number  = {4},
  pages   = {e0000331},
  year    = {2024},
  doi     = {10.1371/journal.pclm.0000331}
}

@article{larsson2023data,
  author  = {Larsson, Aron and Grosse, Christine Uber},
  title   = {Data use and data needs in critical infrastructure risk analysis},
  journal = {Journal of Risk Research},
  volume  = {26},
  number  = {5},
  pages   = {524--546},
  year    = {2023},
  doi     = {10.1080/13669877.2023.2181858}
}

@article{nirandjan2022spatially,
  author  = {Nirandjan, Sadhana and Koks, Elco E. and Ward, Philip J. and Aerts, Jeroen C. J. H.},
  title   = {A spatially-explicit harmonized global dataset of critical infrastructure},
  journal = {Scientific Data},
  volume  = {9},
  number  = {1},
  pages   = {150},
  year    = {2022},
  doi     = {10.1038/s41597-022-01218-4}
}

@article{batista2019harci,
  author  = {Batista e Silva, Filipe and Forzieri, Giovanni and Mar{\'i}n Herrera, Mario Alberto and Bianchi, Alessandra and Lavalle, Carlo and Feyen, Luc},
  title   = {{HARCI-EU}, a harmonized gridded dataset of critical infrastructures in Europe for large-scale risk assessments},
  journal = {Scientific Data},
  volume  = {6},
  number  = {1},
  pages   = {126},
  year    = {2019},
  doi     = {10.1038/s41597-019-0135-1}
}

@article{colombo2025african,
  author  = {Colombo, Silvia and Pant, Raghav and Young, Marcus A. and Thomas, Fred and Russell, Tom and Verschuur, Jasper and Hall, Jim W.},
  title   = {The {African Transport Systems Database} - a geospatial database of multi-modal connected networks},
  journal = {Scientific Data},
  volume  = {13},
  number  = {1},
  pages   = {166},
  year    = {2025},
  doi     = {10.1038/s41597-025-06483-7}
}

@article{gallagher2025surveying,
  author  = {Gallagher, James E. and Oughton, Edward J.},
  title   = {Surveying You Only Look Once ({YOLO}) Multispectral Object Detection Advancements, Applications, and Challenges},
  journal = {IEEE Access},
  volume  = {13},
  pages   = {7366--7395},
  year    = {2025},
  doi     = {10.1109/ACCESS.2025.3526458}
}

@article{li2026synthetic,
  author  = {Li, Evan and Mandakolathur, Bhargav and Ruia, Aryan and Raghavan, Kabir and Gallagher, James E. and Oughton, Edward J.},
  title   = {Synthetic-to-Real Imagery Substitution and Augmentation for Multispectral Landmine Detection},
  journal = {Journal of Student-Scientists' Research},
  volume  = {8},
  year    = {2026},
  doi     = {10.13021/jssr2026.5729}
}

@article{oughton2026telecom,
  author  = {Oughton, Edward J. and Russell, Tom and Oh, Jeongjin and
             Ballan, Sara and Hall, Jim W.},
  title   = {Global vulnerability assessment of mobile telecommunications
             infrastructure to climate hazards using crowdsourced open data},
  journal = {Nature Communications},
  volume  = {17},
  number  = {1},
  pages   = {10793},
  year    = {2026},
  doi     = {10.1038/s41467-026-76197-w},
}

@article{nirandjan2024vulnerability,
  author  = {Nirandjan, Sadhana and Koks, Elco E. and Ye, Mengqi and Pant, Raghav and van Ginkel, Kees C. H. and Aerts, Jeroen C. J. H. and Ward, Philip J.},
  title   = {Review article: Physical vulnerability database for critical infrastructure hazard risk assessments -- a systematic review and data collection},
  journal = {Natural Hazards and Earth System Sciences},
  volume  = {24},
  number  = {12},
  pages   = {4341--4368},
  year    = {2024},
  doi     = {10.5194/nhess-24-4341-2024}
}

@article{ye2024powergrids,
  author  = {Ye, Mengqi and Ward, Philip J. and Bloemendaal, Nadia and Nirandjan, Sadhana and Koks, Elco E.},
  title   = {Risk of tropical cyclones and floods to power grids in Southeast and East Asia},
  journal = {International Journal of Disaster Risk Science},
  volume  = {15},
  number  = {4},
  pages   = {494--507},
  year    = {2024},
  doi     = {10.1007/s13753-024-00573-7}
}

@inproceedings{rolf2024mission,
  author    = {Rolf, Esther and Klemmer, Konstantin and Robinson, Caleb and Kerner, Hannah},
  title     = {Mission Critical -- Satellite Data is a Distinct Modality in Machine Learning},
  booktitle = {Proceedings of the 41st International Conference on Machine Learning},
  series    = {Proceedings of Machine Learning Research},
  volume    = {235},
  year      = {2024},
  eprint    = {2402.01444},
  archivePrefix = {arXiv}
}

@inproceedings{corley2024revisiting,
  author    = {Corley, Isaac A. and Robinson, Caleb and Dodhia, Rahul and Lavista Ferres, Juan M. and Najafirad, Peyman},
  title     = {Revisiting pre-trained remote sensing model benchmarks: Resizing and normalization matters},
  booktitle = {2024 IEEE/CVF Conference on Computer Vision and Pattern Recognition Workshops (CVPRW)},
  year      = {2024},
  doi       = {10.1109/CVPRW63382.2024.00322}
}

@article{tuia2025ai,
  author  = {Tuia, Devis and Schindler, Konrad and Demir, Beg{\"u}m and Zhu, Xiao Xiang and Kochupillai, Mrinalini and D{\v{z}}eroski, Sa{\v{s}}o and van Rijn, Jan N. and Hoos, Holger H. and Del Frate, Fabio and Datcu, Mihai and Markl, Volker and Le Saux, Bertrand and Schneider, Rochelle and Camps-Valls, Gustau},
  title   = {Artificial intelligence to advance Earth observation: A review of models, recent trends, and pathways forward},
  journal = {IEEE Geoscience and Remote Sensing Magazine},
  volume  = {13},
  number  = {4},
  pages   = {119--141},
  year    = {2025},
  doi     = {10.1109/MGRS.2024.3425961}
}
